# From Sensing to Action – 99% Accurate, and Still the Wrong Decision?

MICHAEL BEIGL, Karlsruhe Institute of Technology (KIT), Germany
Michael.Beigl@kit.edu

Wearable computers increasingly not only recognize what happens on and around the body, but act on it: they call for help, give health advice and intervene. In this paper I argue that sensing accuracy alone is not a sufficient criterion for such systems, because accuracy is a property of the sensor, while trust is a property of the decision. I propose an evidence ladder of five steps – signal fidelity, cross-X generalization, decision utility, intervention efficacy and outcome relevance – and show with examples from the literature and from our own work at TECO/KIT that passing one step does not imply readiness for the next. One example is our re-evaluation of five PPG-based glucose estimation methods on 4,626 participants: tested on an independent dataset, all five methods reached $R^2 < 0$, while 100% of their estimates still fell into the clinically acceptable zones A and B of the Clarke error grid. I discuss typical evaluation pitfalls (data leakage, context-blind metrics, base rates and person-specific bias) and derive acceptance criteria from the intended use and the cost of errors instead of universal accuracy thresholds. In sum, a trustworthy closed loop needs uncertainty-aware decisions, light personalization, safety bounds and the explicit option not to act. The article is based on my keynote at the UbiSense Workshop at UbiComp/ISWC 2026 in Shanghai (October 12, 2026), both the slides and the transcript.

## 1 INTRODUCTION

Wearable computers have moved from devices that record data to devices that act on it. A smartwatch with fall detection calls emergency services when the wearer does not respond after a hard fall. Sleep-apnea notifications on the Apple Watch were authorized by the U.S. Food and Drug Administration (FDA) in September 2024. In the same month the FDA authorized the hearing-aid feature of the AirPods Pro as the first over-the-counter hearing-aid software, evaluated in a clinical study with 118 participants (U.S. Food and Drug Administration [FDA], 2024). Closed-loop insulin delivery is on the market after a six-month randomized trial (Brown et al., 2019). Industry’s implicit answer to the question whether consumer wearables are ready to give health advice is therefore yes.

However, each of these functions is tied to a narrow intended use and to a regulatory or clinical trial evidence bar. Much else on the wrist is presented with the same confidence, but without that bar. In research the situation is similar. Most papers in our community report recognition accuracy, F1, $R^2$ or AUC on a dataset, and the evaluation stops there. Frameworks for the validation of measurements exist, e.g., for diagnostic imaging (Fryback & Thornbury, 1991) or for digital measures (Goldsack et al., 2020), but they end where actions begin. Hence, there is no common answer to the question how much evidence a wearable needs before it is justified in acting on its own measurements.

In this paper I address this question from the perspective of wearable system builders. The main objective is to give a practical structure that helps to plan and to judge the evaluation of wearables that act. Therefore, I make the following contributions:

- An evidence ladder with five steps that a wearable must pass before it acts, aligned with existing evidence hierarchies (Section 3).

Author’s address: Michael Beigl, Karlsruhe Institute of Technology (KIT), Karlsruhe, Germany.

- For each step, examples from the literature and from our own work that show typical pitfalls, among them leakage across persons and datasets, metrics that a constant predictor can pass, base-rate effects and person-specific bias (Sections 4 to 7).
- A decision rule that derives the required confidence from the harm and the benefit of an action, and the argument that abstention must be a regular action of a wearable (Section 6).
- A set of building blocks for trustworthy closed-loop wearables and a checklist of the evidence each step requires (Sections 8 and 9).

## 2 ACCURACY IS NOT TRUST

A simple example shows why accuracy is not enough. Assume an earbud that detects a rare condition X with 99% sensitivity and 99% specificity, and assume that one in a thousand people has X. The earbud raises an alarm. How likely is it that the wearer really has X? The intuitive answer is about 99%, sometimes about 50%. The correct answer is about 9%.

Natural frequencies make this easy to follow (Gigerenzer & Hoffrage, 1995). Of 10,000 wearers, 10 have X, and the device detects all of them. Of the 9,990 wearers who do not have X, 1%, i.e., about 100 people, also receive an alarm. Of 110 alarms, 10 are correct (Fig. 1). The device is 99% accurate, but 91% of its alarms are false. Nothing in the sensor changed; the base rate alone determines the result.

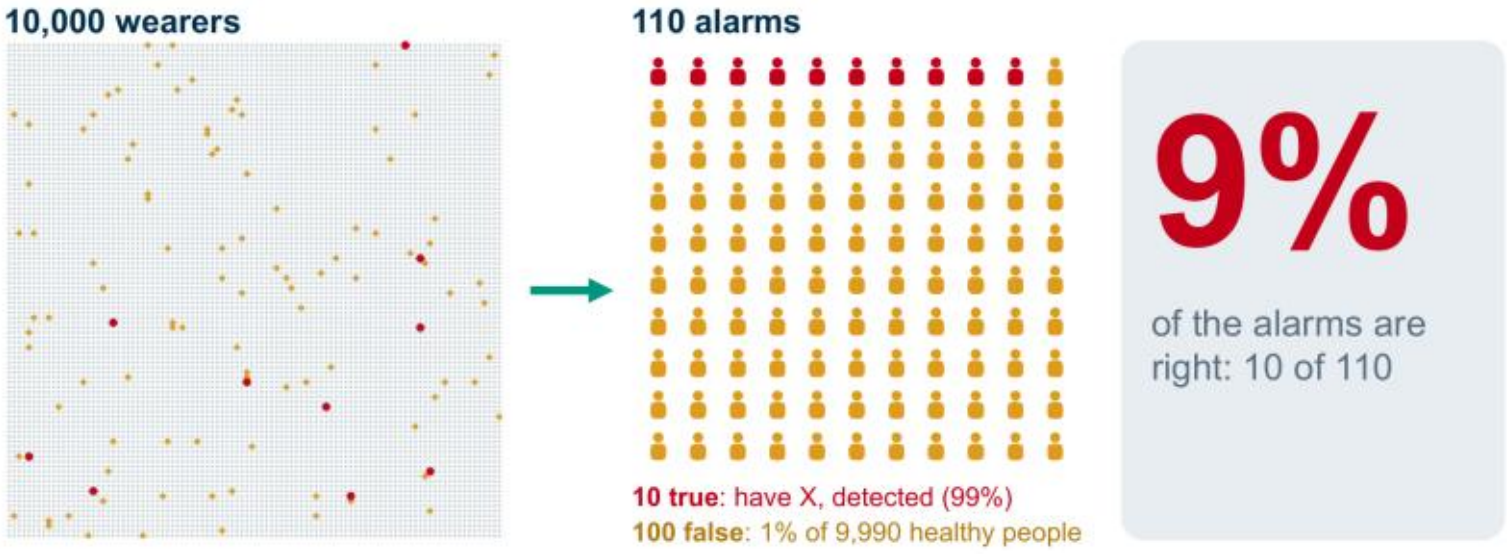

Fig. 1. 99% sensitivity and specificity at a prevalence of 0.1%: of 110 alarms among 10,000 wearers, only 10 are right. Illustrative numbers; own illustration (Beigl/TECO).

Accuracy is a property of the sensor and the model. Trust is a property of the decision: it depends on the base rate, on the cost of an error and on whether the action actually helps. Three questions therefore have to be answered separately: whether we measure right, whether we act right, and whether the measurement is good enough to carry the action.

These are also the questions our clinical partners ask. They are rarely interested in accuracy, F1, $R^2$, AUC or $\kappa$. They want to know whether the system solves a clinical problem, whether it is better than what they do today without it, whether it is beneficial and avoids harm, and whether it is worth the time, as medicine is always under time pressure. If they can solve the problem as well without the system, the system does not help them.

## 3 AN EVIDENCE LADDER FOR WEARABLES THAT ACT

To make the question “are we there?” precise, I split it into five questions. Each question marks a boundary that needs its own evidence (Fig. 2):

1. **S1 Signal fidelity.** Is the phenomenon in the signal at all, and is the signal clean?

2. **S2 Cross-X generalization.** Does the measurement hold under the conditions it will meet, i.e., for new people, datasets, days, situations, placements and devices?
3. **S3 Decision utility.** Does it improve a decision over a simple baseline, at the real base rate and with the real cost of errors?
4. **S4 Intervention efficacy.** Does acting actually change the state of the person?
5. **S5 Outcome relevance.** Is the person better off after months, measured on an outcome that matters?

The first step is about measuring right, the last two steps are about acting right. Steps 2 and 3 decide whether the measurement can carry the action. Passing one step says little about the readiness for the next one.

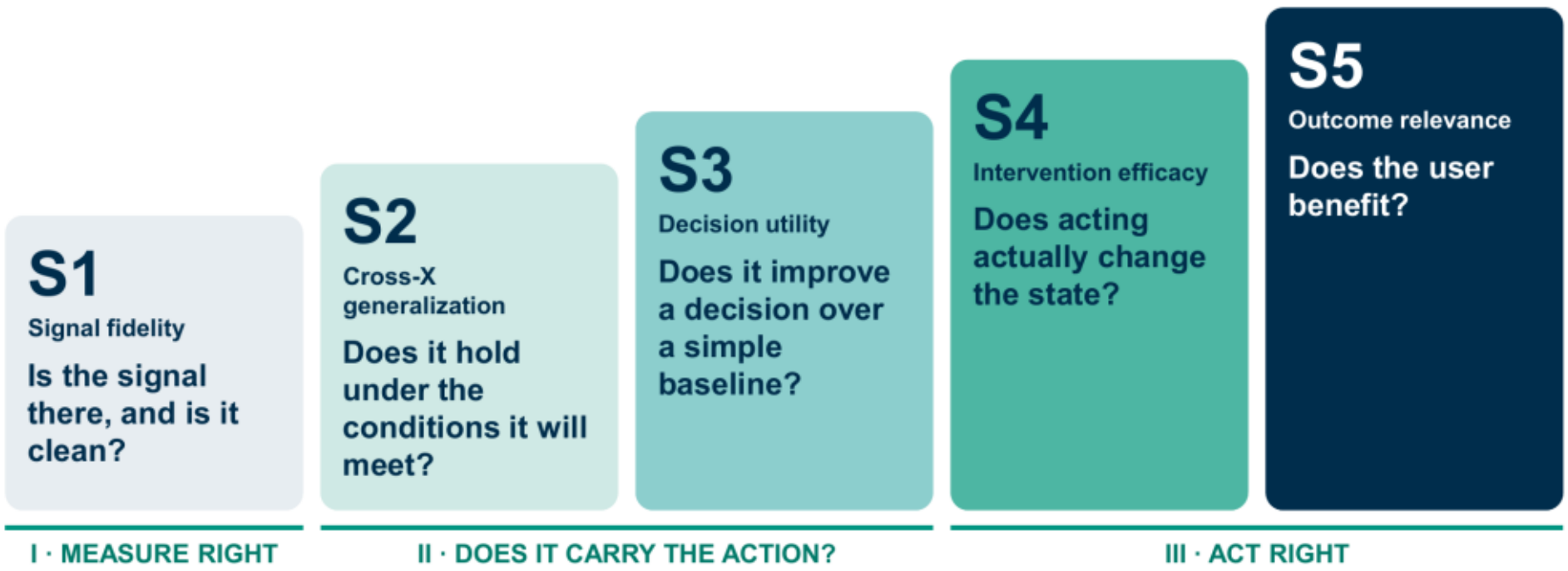

Fig. 2. The evidence ladder: five questions a wearable must answer before it acts. Own illustration (Beigl/TECO).

The idea of graded evidence is not new. Radiology has used a six-level hierarchy of diagnostic efficacy since 1991, from technical quality to patient outcome and societal value (Fryback & Thornbury, 1991). The V3 framework for digital measures distinguishes verification, analytical validation and clinical validation (Goldsack et al., 2020). Table 1 aligns both approximately with the ladder proposed here. Both frameworks cover measurement well, but they stop where actions begin. A wearable that acts needs the remaining steps.

Table 1. Evidence hierarchies compared (approximate alignment).

| Diagnostic imaging (Fryback & Thornbury, 1991) | Digital measures, V3 (Goldsack et al., 2020) | Evidence ladder proposed here |
| --- | --- | --- |
| Technical efficacy | Verification | S1 Signal fidelity |
| Diagnostic accuracy efficacy | Analytical validation | S2 Cross-X generalization |
| Diagnostic thinking efficacy | Clinical validation | S3 Decision utility |
| Therapeutic efficacy | – | S4 Intervention efficacy |
| Patient outcome efficacy | – | S5 Outcome relevance |
| Societal efficacy | – | beyond this article |

# 4 STEP 1: SIGNAL FIDELITY

## 4.1 The signal chain

Step 1 starts long before any model. A wearable biopotential signal passes a chain of components: the electrode and its contact with the skin; the cable and its movement; the pre-amplifier with its input noise, input impedance and common-mode rejection; filtering and an A/D converter with enough resolution and dynamic range for microvolt signals on top of large offsets; the board itself with crosstalk and radio noise; and finally the firmware with clocks, timestamps and packet loss (Fig. 3). Every link can destroy information that no model downstream can recover. In our own ear-ExG work, by far the largest share of the effort went into this chain, not into the model.

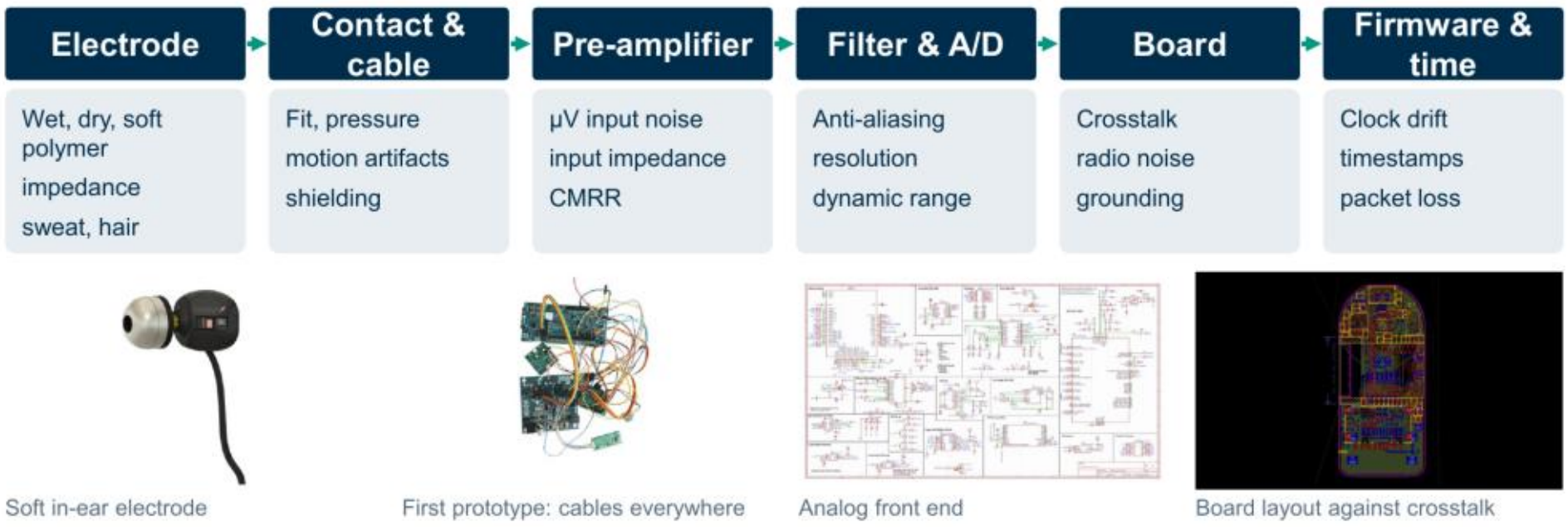

Fig. 3. The signal chain of a wearable biopotential system, with photos from the development of OpenEarable ExG (TECO/KIT).

Whether the chain works can be checked with known physiology. OpenEarable ExG captures EEG, EMG and EOG from the ear (Lepold et al., 2024). Our newest version for sleep studies is a small earpiece for side sleeping with soft in-ear electrodes, PPG, temperature and an IMU, and about 20 hours of battery runtime for multi-night recordings. Together with Heidelberg University we recorded it next to polysomnography (PSG). The alpha rhythm at about 10 Hz must appear when the eyes are closed, and it does (Fig. 4). This is step-1 evidence. Agreement of sleep stages with PSG across people and nights is a different claim, and these recordings do not yet support it. In first prototypes we also overprovision sensors, as this helps to find problems in the chain early.

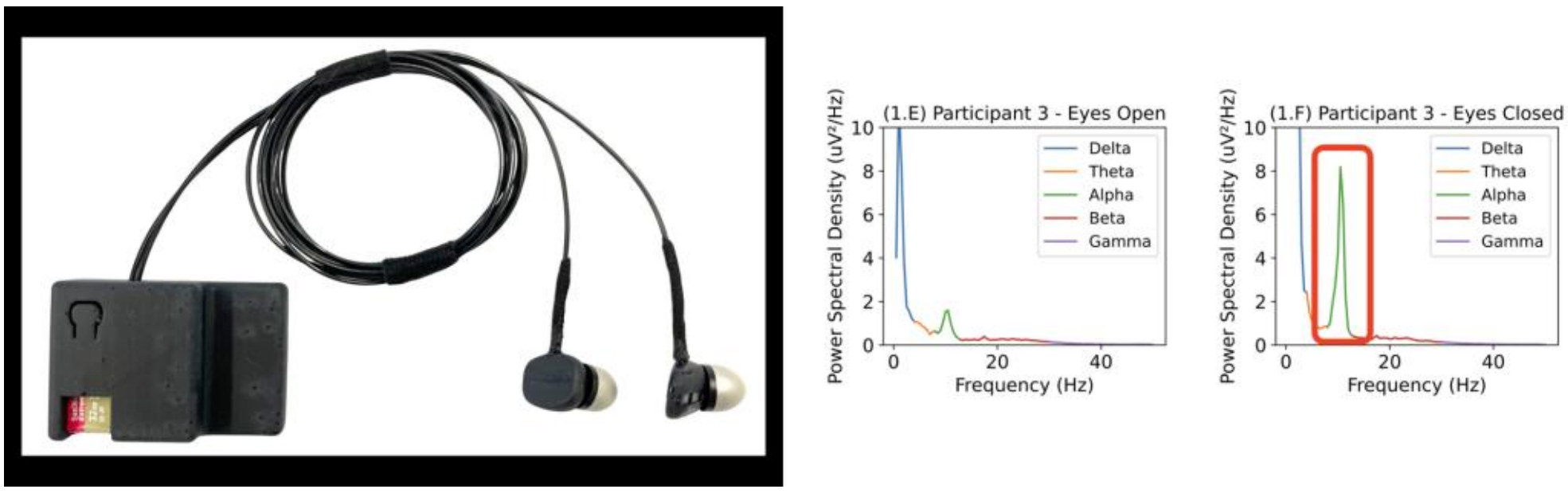

Fig. 4. Left: in-ear ExG earpiece for sleep studies. Right: power spectral density with eyes open and eyes closed; the alpha rhythm (about 10 Hz) appears with eyes closed. TECO/KIT.

### 4.2 Who attaches the sensor?

Signal fidelity also depends on who attaches the sensor. Knierim et al. (2025) compared dry-electrode headphone EEG with a dry full-head EEG in two experiments with 50 participants and 146 recordings. Set up by a trained experimenter in the lab, the headphones reached equal signal quality and recording reliability and were perceived as more wearable. In the field, after self-setup by the participants at home, cognitive-load monitoring remained reliable across recording sessions, with some limitations for wider field use. Hence, fidelity must be shown for the recording the user makes, not only for the best case.

### 4.3 Agreement and chance: Cohen’s $\kappa$

Consider a sleep tracker that always answers “light sleep”. Light sleep makes up roughly half of a typical night; in the example night of Fig. 5 it covers 55% of the epochs. The tracker therefore agrees with PSG in 55% of the epochs, although it carries no information. Cohen’s $\kappa$ corrects for this case: it compares the observed agreement with the agreement expected by chance from the class frequencies. Here both are 55%, so $\kappa = 0$.

Commercial devices are better than this constant, but far from the sleep lab. In a validation of six wrist-worn trackers against PSG with 62 adults, Cohen’s $\kappa$ ranged from 0.21 (Garmin Vivosmart 4) to 0.53 (Apple Watch Series 8), i.e., fair to moderate agreement. All devices detected more than 90% of the sleep epochs, but their specificity, i.e., the detection of wake, was only 29% to 52% (Schyvens et al., 2025). These are the scores that millions of users see every morning.

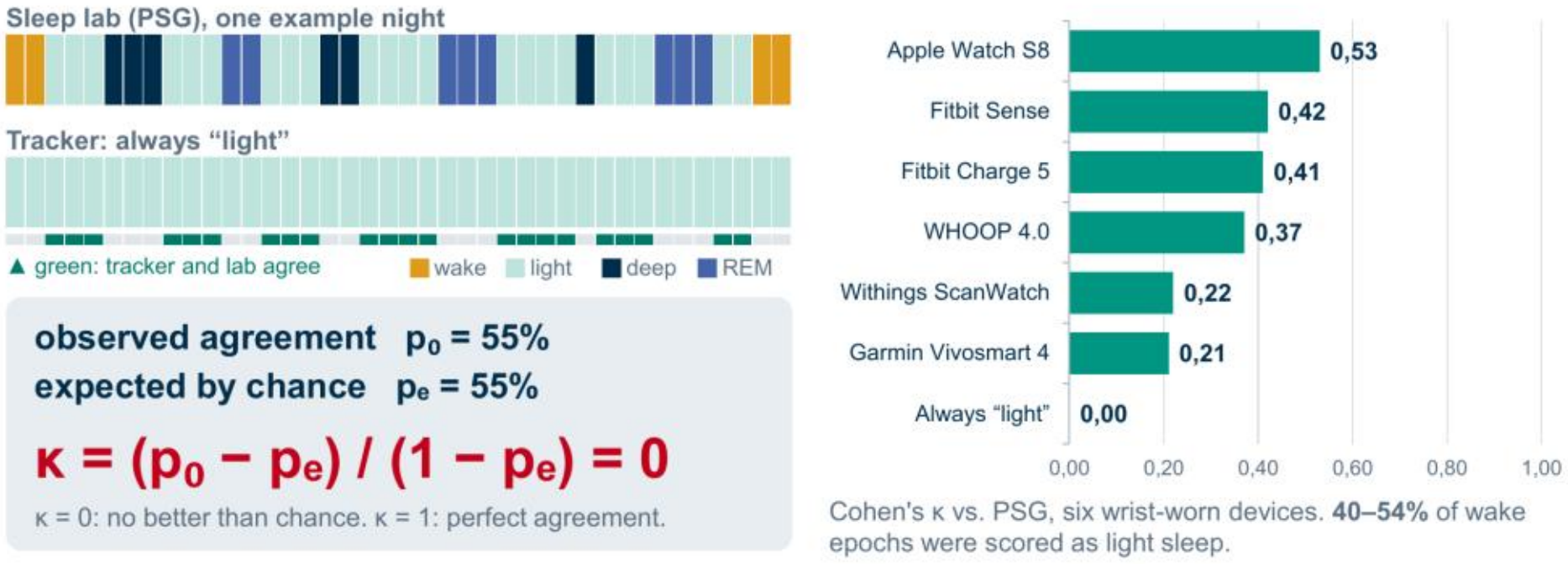

Fig. 5. Left: a tracker that always answers “light” agrees with the sleep lab in 55% of the epochs of an illustrative night, yet $\kappa = 0$. Right: Cohen’s $\kappa$ against PSG for six wrist-worn devices (data: Schyvens et al., 2025). Own illustration.

## 5 STEP 2: CROSS-X GENERALIZATION

### 5.1 Example: glucose estimation from PPG

Non-invasive blood glucose estimation from photoplethysmography (PPG) is a long-standing goal of wearable computing, and the published results look promising: papers report 98.5% to 100% of the estimates in the clinically acceptable zones A and B of the Clarke error grid and $R^2$ values of up to 0.99. As a baseline, consider a model that ignores the sensor completely and al-ways predicts the mean glucose value of its training data. In our analysis, 97% of its estimates fall into Clarke zones A and B.

In our recent work (Ramesh et al., 2026) we re-implemented five representative methods and evaluated them on VitalDB with 4,626 participants. With the random window splits that most of the literature uses, the best model reached $R^2 = 0.60$. Some papers already separated persons correctly: Prabha et al. (2022) reported $R^2 = 0.99$ with a split that left participants out, on data from their own wristband. Re-run on VitalDB, the same method reached $R^2 = 0.05$. Trained on VitalDB and tested on a second, independent dataset (MUST), all five methods reached $R^2 < 0$, i.e., they were worse than always predicting the mean. Still, 100% of their estimates fell into zones A and B. The clinical metric did not detect the failure.

## 5.2 Two kinds of X, two kinds of leakage

Why did the published results look so good? I see two reasons, one for each X (Fig. 6). The first X is the person. With a random window split, windows of every person are in the training and in the test set, so the model can learn to recognize the person and his or her typical glucose level instead of reading glucose from the pulse. The second X is the dataset. A split that leaves persons out is correct, but if all persons come from one study, they share one device, one population, one protocol and one glucose range. A product will meet a new dataset. Leave-person-out is therefore necessary, but not sufficient.

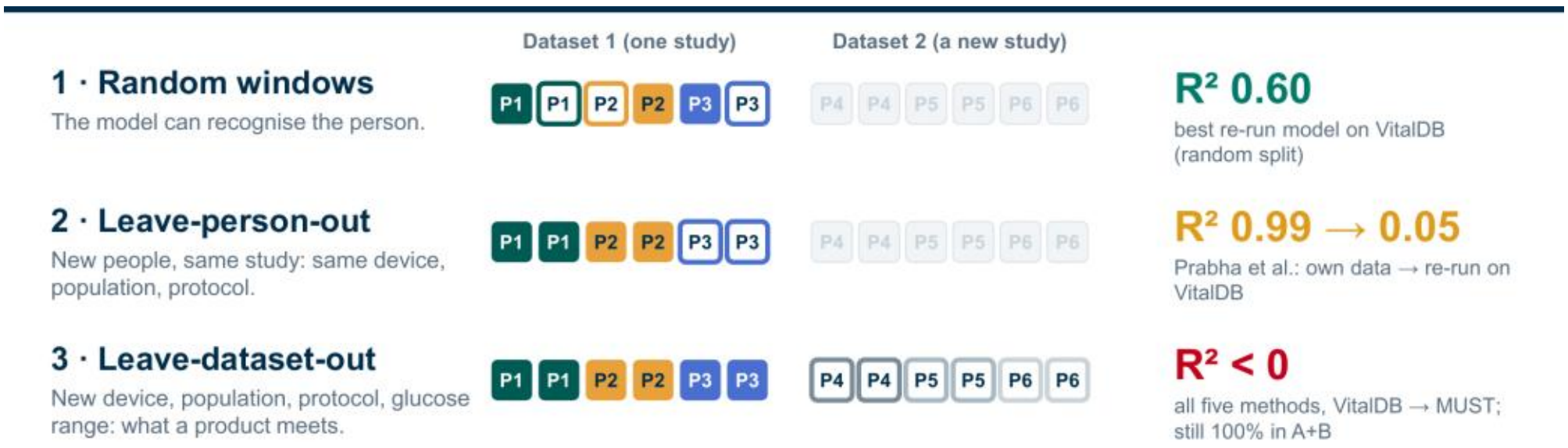

Fig. 6. Three ways to split data, and what happened to PPG-based glucose estimation (Ramesh et al., 2026; original person-split result: Prabha et al., 2022). Filled = training window, outlined = test window, grey = not used, P = person. Own illustration.

Leakage of this kind is not specific to glucose estimation or to wearables. Kapoor and Narayanan (2023) found that data leakage affects at least 294 papers across 17 scientific fields and leads to overoptimistic results.

## 5.3 Identifying X

Generalization always refers to something that changes between training and use; I call this X (Table 2). For a model that will be used by new people, X includes the person, and leave-person-out is the minimum. For a product, X also includes the dataset, i.e., another device, population and protocol. The day, the activity, the placement of the sensor and the device matter as well. The setting is another X: the PAAWS dataset pairs labeled laboratory and free-living accelerometer data in order to study exactly this transition (Potter et al., 2025). The body is a further X, as pulse oximetry is biased by skin pigmentation (Section 6.4). My recommendation is to identify X from the planned deployment, to split the data by X and to report the results per X. Leakage is then simply X being in the training and the test set at the same time.

Table 2. Typical X and how to test against them.

| X: what changes | How to test against X |
| --- | --- |
| Person | Leave-one-person-out |
| Dataset: device, population, protocol | Leave-one-dataset-out: train on one study, test on another |
| Session, day, week | Train on early days, test on later days |
| Activity, situation, context | Leave-one-context-out |
| Setting: lab vs. everyday life | Train in the lab, test in free living |
| Body: skin tone, anatomy, fit | Stratify and report by skin tone, anatomy, fit |
| Sensor placement, orientation | Re-attach, rotate, use another body position |
| Device, firmware | Leave-one-device-out |

Each X can break a model, and optimizing for one X can hurt another. Personalization is an example. CRoP (Kaur et al., 2025) addresses the intra-user problem: models personalized on data from one context can lose accuracy in other contexts of the same user. A personalized model therefore has to be tested across the situations of that person.

### 5.4 Calibration for X = person

One answer to X = person is a short calibration for the individual user. PracticalBP (Li et al., 2025) estimates blood pressure continuously from a wrist-worn device with a single calibration record and reports errors of $-1.49 \pm 7.89$ mmHg systolic and $-0.83 \pm 6.23$ mmHg diastolic, within the AAMI standard. BayaHAR (Burzer et al., 2026), our ISWC note, adapts a pre-trained activity classifier to a new user in closed form, without gradients and on the device. With three seconds of calibration data per activity, macro-F1 on unseen users improves by 2.8 to 33.4 points across four datasets; without calibration it falls back to zero-shot behavior. However, being within a standard does not yet mean being good enough for a decision. This is the subject of step 3.

## 6 STEP 3: DECISION UTILITY

### 6.1 Within the standard, but not reliable for the individual

The validation standard for blood-pressure devices accepts a mean error of up to 5 mmHg and a standard deviation of up to 8 mmHg, tested on at least 85 subjects (Stergiou et al., 2018). Assume a person with a true systolic pressure of 135 mmHg, a treatment threshold of 140 mmHg, and a device whose single readings scatter with a standard deviation of 8 mmHg around the true value. Under a normal error model, 27% of the readings, i.e., about one in four, indicate treatment. If the device in addition uses the mean bias the standard allows and reads 5 mmHg too high for this person, the distribution is centered at 140 mmHg, and every second reading indicates treatment. The device passes the standard in both cases. This is acceptable for a population, but for the individual close to the threshold the result is a coin flip.

The obvious remedy is averaging. With two readings per day over one week, the standard deviation of the mean of 14 readings shrinks from 8 to about 2.1 mmHg, and false treatment decisions drop from 27% to about 1%. If the device is biased for this person, however, averaging produces a very precise wrong result: still 50% (Fig. 7). Averaging removes noise, not bias. Bias is often person-specific, e.g., due to skin, arm circumference, fit or the individual device. This is a cross-X problem, and more data from the same person does not solve it.

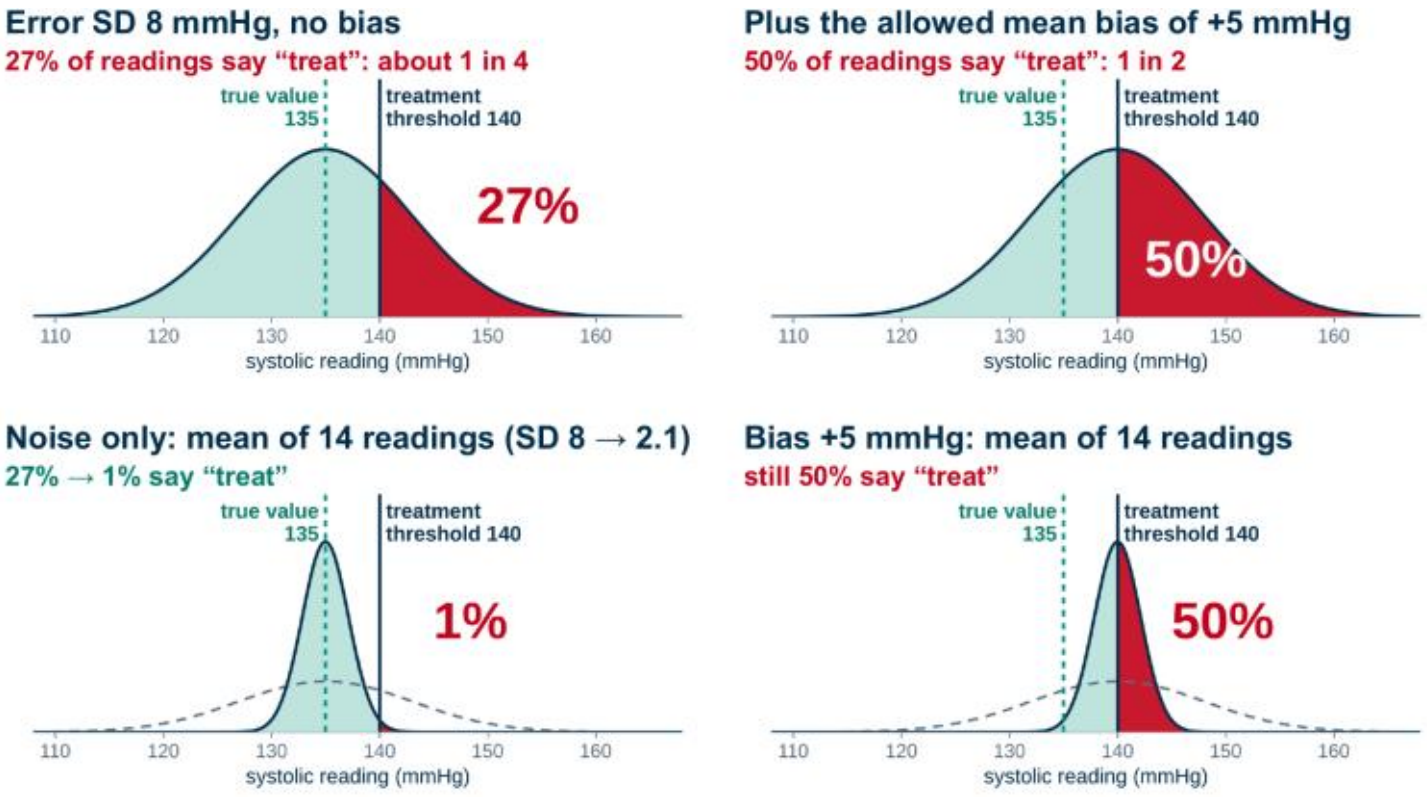

Fig. 7. Top: single readings of a device that passes the standard, without and with the allowed bias. Bottom: mean of 14 readings. Illustrative calculation with a normal error model; own illustration.

The same effect appears without any medical device. Thomson et al. (2019) compared wrist-based heart rate with ECG across exercise intensities and found mean absolute percentage errors of 2.4% to 5.1% for the Apple Watch and 3.9% to 13.5% for the Fitbit Charge HR 2. At 150 beats per minute, an error of 13.5% corresponds to about 20 beats. With a maximum heart rate of 190 and the common five-zone model, the true value can therefore lie anywhere between zone 2 and zone 4. Energy expenditure is less accurate still: a systematic review found mean absolute percentage errors above 30% for every brand tested (Germini et al., 2022). If the watch shows 500 kcal, the true value may lie between about 350 and 650 kcal. This is sufficient for a trend, but not for a decision that depends on the training zone or the calorie count.

## 6.2 Same accuracy, different population

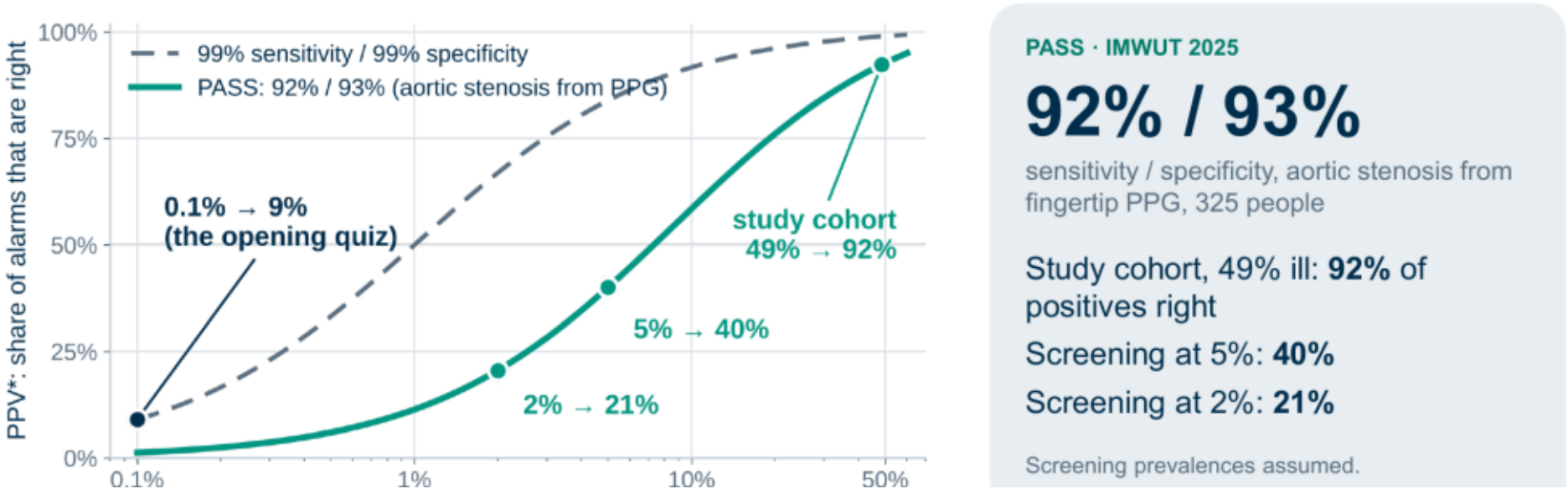

Fig. 8. Positive predictive value (PPV, the share of alarms that are right) as a function of the base rate, for the earbud of Section 2 and for PASS (Kang et al., 2025; screening prevalences assumed). Own illustration.

The base-rate effect from Section 2 also applies to real systems. PASS (Kang et al., 2025) screens for aortic stenosis from fingertip PPG and reports 91.9% sensitivity and 92.8% specificity in a clinical cohort of 325 people, 158 of whom had confirmed stenosis. In this cohort a positive result is correct in about 92% of the cases. In a screening population the base rate is much lower. At an assumed prevalence of 5%, a positive result is correct in about 40% of the cases; at 2%, in only about 21% (Fig. 8). The prevalences are assumptions, but the arithmetic is not. Model and accuracy are the same; only the population changed. Hence, results should be reported at the operating point and the base rate at which the decision will be made.

The Apple Heart Study (Perez et al., 2019) is one of the most successful studies of the field, and it also shows the steps. The study enrolled 419,297 people. 2,161 of them (0.52%) received an irregular-pulse notification. Among the 450 notified participants who returned an analyzable ECG patch, atrial fibrillation was found in 34%. The patches were applied on average about 13 days after the notification, and atrial fibrillation is intermittent. Compared with a simultaneous ECG patch recording, the notification had a positive predictive value of 0.84. This is a large and careful step-3 study. Whether the notification made anyone better off (step 5) was not part of the study question (Fig. 9).

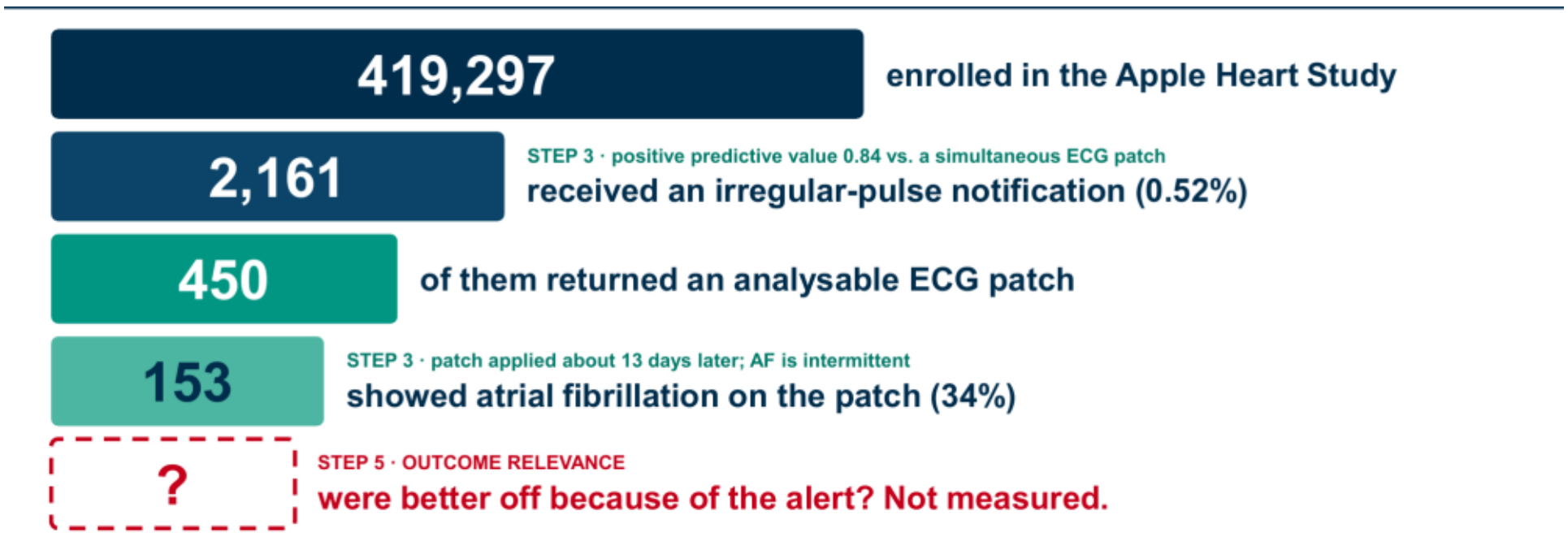

Fig. 9. The Apple Heart Study read along the evidence ladder (numbers: Perez et al., 2019). Own illustration.

### 6.3 Comparison with the simplest alternative

The question that separates a result from a justification is: better than what? In the glucose study the answer was: not better than the training mean. For sleep stages the baseline is a constant “light sleep”. Every claim at step 3 therefore needs a comparison with the cheapest alternative, i.e., doing nothing, the training mean, a constant class, a simple rule, a cheaper sensor or the user’s own judgment. For a clinician, the baseline is what they do today without the system.

### 6.4 Person-specific bias

Person-specific bias is not a hypothetical problem. Sjoding et al. (2020) compared pulse-oximeter readings with arterial blood gas measurements. Occult hypoxemia, i.e., an arterial oxygen saturation below 88% while the oximeter showed 92% to 96%, occurred in about 12% of the readings in Black patients versus about 4% in White patients in one cohort, and in about 17% versus 6% in a multicenter cohort. More readings from the same patient would not change this. Regulators follow the cross-X logic: the FDA’s draft guidance on pulse oximeters from January 2025 (FDA, 2025) recommends clinical studies with 150 or more participants distributed across skin-tone groups. Our community also works on the problem: DermaGlow (Hamid et al., 2025) quantifies melanin, erythema and skin tone with wearable optical spectroscopy, which can serve as a basis for correcting such readings. The bias has to be measured across X and then corrected; where this is not possible, the system should abstain for the people it does not serve.

### 6.5 Required confidence from harm and benefit

How sure must a system be before it acts? Decision theory gives a simple answer (Pauker & Kassirer, 1980). Let p be the calibrated probability that acting is right, B the benefit if it is right and H the harm if it is wrong. Acting pays off if $p \cdot B > (1 - p) \cdot H$, i.e., if

$$p > H / (B + H).$$

If acting wrongly harms nine times more than acting rightly helps, the system should only act above a confidence of 90%. Fig. 10 places actions on a scale of required confidence. A suggestion to take a break costs almost nothing when it is wrong, so about 10% can be sufficient. A fall alert that first asks the user whether everything is fine lowers the harm of a false alarm, so about 20% may suffice. A change of the training plan, where harm and benefit are similar, needs about 50%. An automatic insulin dose needs 95% or more. The ratios are illustrative, the rule is not.

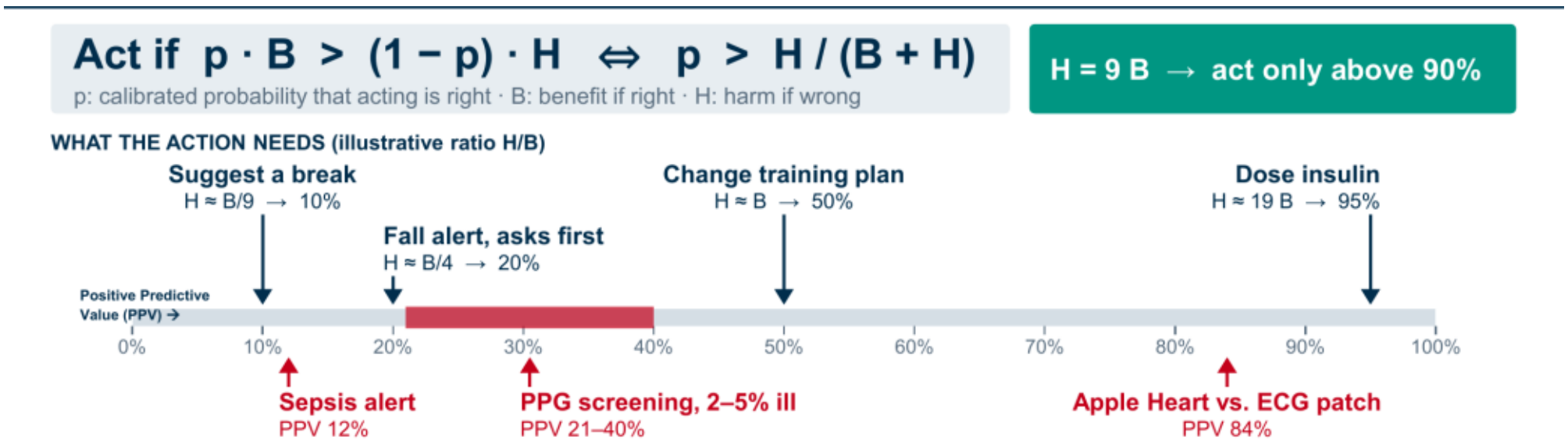

Fig. 10. Top: confidence required by different actions (illustrative harm/benefit ratios). Bottom: what systems deliver at their base rate (PPVs from Kang et al., 2025, with assumed prevalences; Perez et al., 2019; Wong et al., 2021). Own illustration.

The lower part of Fig. 10 shows what systems deliver at their real base rate. The earbud from Section 2 reaches 9%. A widely deployed hospital sepsis prediction model, validated externally on 38,455 hospitalizations, had a positive predictive value of 12% and a sensitivity of 33%, i.e., it missed two thirds of the sepsis cases (Wong et al., 2021). PPG screening at a low base rate reaches 21% to 40%, and the notification of the Apple Heart Study 84% against a simultaneous ECG. An alarm that is right in 9% of the cases justifies a reminder, not an injection.

### 6.6 Abstention as an action

This leads to an action that is rarely considered: not to act. When the confidence is below the threshold derived from the cost of errors, when the situation is outside the tested X (an unfamiliar person, day, activity or placement), or when an action would leave the safety bounds, the system should wait, ask the user or hand over to a human. The ingredients exist. Xu et al. (2025) provide clinicians with an uncertainty estimate for every prediction of persistent post-surgical pain, validated in a prospective study with 782 patients. Hi-OSCAR (McCarthy et al., 2025) recognizes known activities and rejects activities it has never seen. The fall alert that first asks the user is a form of abstention that is already built into a product.

# 7 STEPS 4 AND 5: INTERVENTION EFFICACY AND OUTCOME RELEVANCE

## 7.1 Testing the intervention against a sham

Assume the measurement carries the action. Does the action itself work, beyond expectation effects? Few studies in our field test an intervention against a sham or placebo condition. Kim et al. (2025) made the heartbeat perceptible through heartbeat-synchronized vibration from a Fitbit-based wearable while 30 participants watched fear- and amusement-inducing film clips. The study compared three conditions: real-time feedback, non-synchronized sham feedback and no feedback. Exploratory analyses showed less emotional disturbance during fear clips, but the effect did not remain significant after correction for multiple comparisons, and the feedback modulated arousal rather than valence. To me this is how honest step-4 evidence looks: a sham control, a correction for multiple comparisons and a clear statement of the boundary conditions, published although the answer is “not yet”.

It is not an isolated case. In our systematic review of affective wearable haptic interventions (Lee et al., 2026), most of the 83 studies were lab-based with small samples, and self-reports often disagreed with physiological measures. A working sensor is not evidence that the intervention works.

## 7.2 Outcomes over months

Step 5 asks whether the person is better off, and this requires months and an outcome that matters. A review of 136 studies on closed-loop sensing and intervention for ingestion health shows the current state: the field has concentrated on detection performance, while interventions are often evaluated only briefly (Fang et al., 2025). Two examples show what an answer to step 5 can look like. The clinical reference is closed-loop insulin delivery: in a randomized trial with 168 people over six months, the time in the target glucose range rose from 61% to 71% with the closed loop, while it stayed at 59% in the control group (Brown et al., 2019). Our own community shows that long studies in everyday life are feasible: Ponnada et al. (2025) followed 177 participants who answered smartwatch micro-prompts over twelve months, with 1.37 million µEMA prompts in total. This study does not measure a health benefit, but it shows that year-long field studies with wearables can be done.

# 8 BUILDING BLOCKS OF A CLOSED LOOP

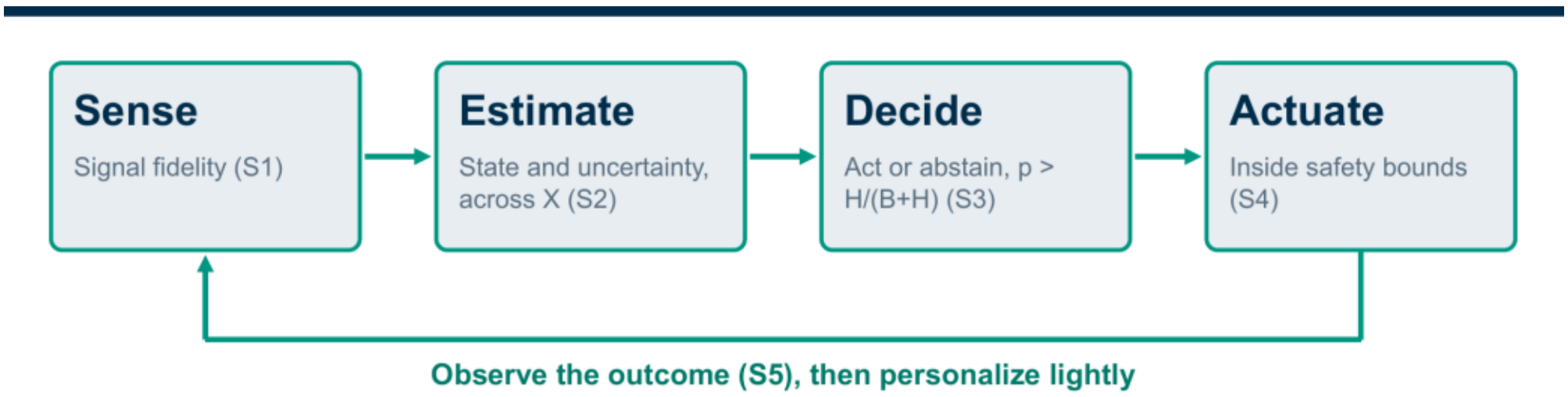

Fig. 11. A closed loop as a chain of evidence obligations. Own illustration (Beigl/TECO).

Taken together, a closed loop needs more than a classifier (Fig. 11). It must sense with verified signal fidelity (S1); estimate a state together with its uncertainty, across the relevant X (S2); decide to act or to abstain based on the cost of errors, $p > H/(B + H)$ (S3); actuate within safety bounds (S4); and observe the outcome (S5) before it personalizes, which should be done careful-ly and tested across the situations of the person. Each building block corresponds to one step of the ladder and brings its own evidence obligation.

## 9 CONCLUSION

In this paper I proposed an evidence ladder for wearables that act and illustrated each step with examples from the literature and from our own work. Table 3 summarizes the evidence each step requires and the typical trap. In addition, every acting system needs safety bounds and the option to abstain.

Table 3. Before a wearable acts: what evidence do we owe?

| Question | Evidence we owe | Typical trap |
| --- | --- | --- |
| S1 Is the signal there? | Electrode, contact, amplification and A/D verified; known physiology reproduced | Blaming the model for a bad signal |
| S2 Does it hold across X? | Identify X (person, dataset, day, activity, placement, skin, device); split and report per X | Window-level splits; testing only the easy X |
| S3 Is the decision better? | Gain over a simple baseline at the real base rate; act only above $H/(B + H)$ | Metrics a constant can pass |
| S4 Does the action work? | Sham- or baseline-controlled test of the action | Proving the sensor, not the action |
| S5 Does the user benefit? | Benefit over months on a meaningful endpoint | Session-long demonstrations |

As ubiquitous computing moves from recognizing to acting, our systems should be evaluated not only by what they can measure, but by whether their measurements are trustworthy enough to act on, and whether those actions deliver real benefit to the people who wear them. Today, the evidence for recognition often reaches step 2 or 3; for acting, it rarely goes beyond. Closing this gap is the research agenda of closed-loop wearable computing.

## REFERENCES

Brown, S. A., Kovatchev, B. P., Raghinaru, D., Lum, J. W., Buckingham, B. A., Kudva, Y. C., Laffel, L. M., Levy, C. J., Pinsker, J. E., Wadwa, R. P., Dassau, E., Doyle, F. J., III, Anderson, S. M., Church, M. M., Dadlani, V., Ekhlaspour, L., Forlenza, G. P., Isganaitis, E., Lam, D. W., . . . Beck, R. W. (2019). Six-month randomized, multicenter trial of closed-loop control in type 1 diabetes. *New England Journal of Medicine, 381*(18), 1707–1717. https://doi.org/10.1056/NEJMoa1907863

Burzer, M., Riedel, T., Beigl, M., & Röddiger, T. (2026). BayaHAR: Lightweight Bayesian few-shot user adaptation for on-device personalized human activity recognition. In *Proceedings of the 2026 ACM International Symposium on Wearable Computers (ISWC ’26)* (pp. 15–21). Association for Computing Machinery. https://publikationen.bibliothek.kit.edu/1000197801

Fang, J., Zhou, Y., Chan, K. I., Li, J., Sun, Z., Li, Z., Fu, Z., Piao, H., Xu, H., Wang, Y., & Shi, Y. (2025). A review of behavioral closed-loop paradigm from sensing to intervention for ingestion health. *Proceedings of the ACM on Interactive, Mobile, Wearable and Ubiquitous Technologies, 9*(4). https://doi.org/10.1145/3770668

Fryback, D. G., & Thornbury, J. R. (1991). The efficacy of diagnostic imaging. *Medical Decision Making, 11*(2), 88–94. https://doi.org/10.1177/0272989X9101100203

Germini, F., Noronha, N., Borg Debono, V., Abraham Philip, B., Pete, D., Navarro, T., Keepanasseril, A., Parpia, S., de Wit, K., & Iorio, A. (2022). Accuracy and acceptability of wrist-wearable activity-tracking devices: Systematic review of the literature. *Journal of Medical Internet Research, 24*(1), e30791. https://doi.org/10.2196/30791

Gigerenzer, G., & Hoffrage, U. (1995). How to improve Bayesian reasoning without instruction: Frequency formats. *Psychological Review, 102*(4), 684–704. https://doi.org/10.1037/0033-295X.102.4.684

Goldsack, J. C., Coravos, A., Bakker, J. P., Bent, B., Dowling, A. V., Fitzer-Attas, C., Godfrey, A., Godino, J. G., Gujar, N., Izmailova, E., Manta, C., Peterson, B., Vandendriessche, B., Wood, W. A., Wang, K. W., & Dunn, J. (2020). Verification, analytical validation, and clinical validation (V3): The foundation of determining fit-for-purpose for Biometric Monitoring Technologies (BioMeTs). *npj Digital Medicine, 3*, 55. https://doi.org/10.1038/s41746-020-0260-4

Hamid, T., Flores, P., Byun, J., Courtney, E. C., Quinn, K. C., & Watson, A. (2025). DermaGlow: Objective quantification of melanin, erythema and skin-tone using wearable optical spectroscopy. *Proceedings of the ACM on Interactive, Mobile, Wearable and Ubiquitous Technologies, 9*(2). https://doi.org/10.1145/3729474

Kang, L., Yang, R., Liu, Y., Zhou, A., Ma, H., & Cui, H. (2025). PASS: A novel PPG-based aortic stenosis screening system. *Proceedings of the ACM on Interactive, Mobile, Wearable and Ubiquitous Technologies, 9*(3). https://doi.org/10.1145/3749548

Kapoor, S., & Narayanan, A. (2023). Leakage and the reproducibility crisis in machine-learning-based science. *Patterns, 4*(9), 100804. https://doi.org/10.1016/j.patter.2023.100804

Kaur, S., Gump, A., Xin, J., Xiao, Y., Sharma, H., Benway, N. R., Preston, J. L., & Salekin, A. (2025). CRoP: Context-wise robust static human-sensing personalization. *Proceedings of the ACM on Interactive, Mobile, Wearable and Ubiquitous Technologies, 9*(2). https://doi.org/10.1145/3729483

Kim, M. M., Whitmore, N. W., Chua, P., Pei, S., Abdalla, M., & Maes, P. (2025). Exploring the emotional effects of enhanced interoception via heartbeat-synchronized haptic feedback. *Proceedings of the ACM on Interactive, Mobile, Wearable and Ubiquitous Technologies, 9*(4), Article 183. https://doi.org/10.1145/3770663

Knierim, M. T., Zimny, C., Ivucic, G., & Röddiger, T. (2025). Advancing wearable BCI: Headphone EEG for cognitive load detection in lab and field. *Proceedings of the ACM on Interactive, Mobile, Wearable and Ubiquitous Technologies*, *9*(1). https://doi.org/10.1145/3712283

Lee, J., Röddiger, T., Makarem, S., Riedel, T., Kunze, K., & Beigl, M. (2026). Affective wearable haptic interventions: A systematic literature review. *Proceedings of the ACM on Interactive, Mobile, Wearable and Ubiquitous Technologies, 10*(1). https://doi.org/10.1145/3790116

Lepold, P., Röddiger, T., King, T., Kunze, K., Maurer, C., & Beigl, M. (2024). OpenEarable ExG: Open-source hardware for ear-based biopotential sensing applications. In *Companion of the 2024 ACM International Joint Conference on Pervasive and Ubiquitous Computing (UbiComp Companion ’24)*. https://doi.org/10.1145/3675094.3678480

Li, C., Peng, J., Hu, Q., Chen, L., Huang, Y., Wu, S., Cheng, W., & Zhang, Q. (2025). PracticalBP: Continuous cuffless blood pressure monitoring with only one record for calibration. *Proceedings of the ACM on Interactive, Mobile, Wearable and Ubiquitous Technologies, 9*(3). https://doi.org/10.1145/3749486

McCarthy, C., Quirijnen, L., van Zandwijk, J. P., Geradts, Z., & Worring, M. (2025). Hi-OSCAR: Hierarchical open-set classifier for human activity recognition. *Proceedings of the ACM on Interactive, Mobile, Wearable and Ubiquitous Technologies, 9*(4), Article 199. https://doi.org/10.1145/3770681

Pauker, S. G., & Kassirer, J. P. (1980). The threshold approach to clinical decision making. *New England Journal of Medicine, 302*(20), 1109–1117. https://doi.org/10.1056/NEJM198005153022003

Perez, M. V., Mahaffey, K. W., Hedlin, H., Rumsfeld, J. S., Garcia, A., Ferris, T., Balasubramanian, V., Russo, A. M., Rajmane, A., Cheung, L., Hung, G., Lee, J., Kowey, P., Talati, N., Nag, D., Gummidipundi, S. E., Beatty, A., Hills, M. T., Desai, S., . . . Turakhia, M. P. (2019). Large-scale assessment of a smartwatch to identify atrial fibrillation. *New England Journal of Medicine, 381*(20), 1909–1917. https://doi.org/10.1056/NEJMoa1901183

Ponnada, A., Wang, S. D., Li, J., Wang, W.-L., Dunton, G. F., Hedeker, D., & Intille, S. S. (2025). Longitudinal user engagement with microinteraction ecological momentary assessment (μEMA). *Proceedings of the ACM on Interactive, Mobile, Wearable and Ubiquitous Technologies, 9*(3), Article 121. https://doi.org/10.1145/3749541

Potter, V., Tran, H., Mobley, D., Bertisch, S. M., John, D., & Intille, S. (2025). The Physical Activity Assessment using Wearable Sensors (PAAWS) dataset: Labeled laboratory and free-living accelerometer data. *Proceedings of the ACM on Interactive, Mobile, Wearable and Ubiquitous Technologies, 9*(4). https://doi.org/10.1145/3770639

Prabha, A., Yadav, J., Rani, A., & Singh, V. (2022). Intelligent estimation of blood glucose level using wristband PPG signal and physiological parameters. *Biomedical Signal Processing and Control, 78*, 103876.

Ramesh, S., Neufeld, M., Küttner, M., Röddiger, T., & Beigl, M. (2026). Reassessing the feasibility of PPG-based non-invasive blood glucose level estimation. In *Proceedings of the 2026 ACM International Symposium on Wearable Computers (ISWC ’26), Note*. arXiv:2608.01820.

Schyvens, A.-M., Peters, B., Van Oost, N. C., Aerts, J.-M., Masci, F., Neven, A., Dirix, H., Wets, G., Ross, V., & Verbraecken, J. (2025). A performance validation of six commercial wrist-worn wearable sleep-tracking devices for sleep stage scoring compared to polysomnography. *SLEEP Advances, 6*(2), zpaf021. https://doi.org/10.1093/sleepadvances/zpaf021

Sjoding, M. W., Dickson, R. P., Iwashyna, T. J., Gay, S. E., & Valley, T. S. (2020). Racial bias in pulse oximetry measurement. *New England Journal of Medicine, 383*(25), 2477–2478. https://doi.org/10.1056/NEJMc2029240

Stergiou, G. S., Alpert, B., Mieke, S., Asmar, R., Atkins, N., Eckert, S., Frick, G., Friedman, B., Graßl, T., Ichikawa, T., Ioannidis, J. P., Lacy, P., McManus, R., Murray, A., Myers, M., Palatini, P., Parati, G., Quinn, D., Sarkis, J., . . . O’Brien, E. (2018). A universal standard for the validation of blood pressure measuring devices: Association for the Advancement of Medical Instrumentation/European Society of Hypertension/International Organization for Standardization (AAMI/ESH/ISO) Collaboration Statement. *Hypertension, 71*(3), 368–374. https://doi.org/10.1161/HYPERTENSIONAHA.117.10237

Thomson, E. A., Nuss, K., Comstock, A., Reinwald, S., Blake, S., Pimentel, R. E., Tracy, B. L., & Li, K. (2019). Heart rate measures from the Apple Watch, Fitbit Charge HR 2, and electrocardiogram across different exercise intensities. *Journal of Sports Sciences, 37*(12), 1411–1419. https://doi.org/10.1080/02640414.2018.1560644

U.S. Food and Drug Administration. (2024, September 12). *FDA authorizes first over-the-counter hearing aid software* [Press release]. https://www.fda.gov/news-events/press-announcements/fda-authorizes-first-over-counter-hearing-aid-software

U.S. Food and Drug Administration. (2025). *Pulse oximeters for medical purposes – Non-clinical and clinical performance testing, labeling, and premarket submission recommendations* [Draft guidance, issued January 7, 2025].

Wong, A., Otles, E., Donnelly, J. P., Krumm, A., McCullough, J., DeTroyer-Cooley, O., Pestrue, J., Phillips, M., Konye, J., Penoza, C., Ghous, M., & Singh, K. (2021). External validation of a widely implemented proprietary sepsis prediction model in hospitalized patients. *JAMA Internal Medicine, 181*(8), 1065–1070. https://doi.org/10.1001/jamainternmed.2021.2626

Xu, Z., Zhang, J., Haroutounian, S., Liu, H., Cao, Z., Messner, G. R., Alaverdyan, H. B., Ahuja, S., Koshy, R., Hanns, J., Frumkin, M., Rodebaugh, T. L., & Lu, C. (2025). Incorporating uncertainty in predictive models using mobile sensing and clinical data: A case study on persistent post-surgical pain. *Proceedings of the ACM on Interactive, Mobile, Wearable and Ubiquitous Technologies, 9*(2), Article 58. https://doi.org/10.1145/3729488